\pdfoutput=1

\documentclass[11pt]{article}

\newif\ifarxiv
\arxivtrue

\usepackage[]{authblk}
\usepackage{mdframed}
\usepackage{setspace}
\usepackage{multirow}
\usepackage{amsmath} 
\usepackage{multirow}
\usepackage{booktabs}
\usepackage{hhline}

\usepackage{colortbl}
\usepackage{arydshln}
\usepackage{xspace}

\usepackage{subfig}

\usepackage{graphicx}

\usepackage[T1]{fontenc}

\usepackage{inputenc}
\usepackage{microtype}

\usepackage{inconsolata}
\usepackage{csquotes}

\usepackage{todonotes}

\makeatletter
\renewcommand\AB@affilsepx{, \protect\Affilfont}
\makeatother

\ifarxiv
  \usepackage[final]{acl}
\else
  \usepackage[review]{acl}
\fi
\let\oldfootnotetext\footnotetext
\renewcommand{\footnotetext}[1]{%
  \begingroup%
  \renewcommand{\thefootnote}{\ensuremath{*}}%
  \oldfootnotetext{#1}%
  \endgroup%
}

\usepackage{times}

\usepackage{booktabs}
\usepackage{siunitx}
\usepackage{latexsym}
\usepackage{graphicx}
\usepackage{tabu}
\usepackage{multirow}
\usepackage{makecell}
\usepackage{amssymb}
\usepackage[normalem]{ulem}
\usepackage{listings}
\graphicspath{{figures/}}

\definecolor{promptbg}{RGB}{244,247,251}
\definecolor{promptrule}{RGB}{31,95,139}
\lstdefinestyle{prompt}{%
  basicstyle=\sffamily\scriptsize\linespread{1.05}\selectfont,
  breaklines=true,
  breakatwhitespace=false,
  columns=fullflexible,
  keepspaces=true,
  backgroundcolor=\color{promptbg},
  frame=l,
  framerule=1.6pt,
  rulecolor=\color{promptrule},
  framesep=6pt,
  xleftmargin=8pt,
  xrightmargin=2pt,
  aboveskip=3pt,
  belowskip=4pt,
  showstringspaces=false,
}

\newcommand{\strategyatk}{\ensuremath{\mathrm{strategy}@k}}
\newcommand{\passatk}{\ensuremath{\mathrm{pass}@k}}

\newenvironment{promptbox}[1]{%
  \par\medskip\noindent
  \begin{minipage}{\columnwidth}%
    {\sffamily\small\bfseries\color{promptrule}#1}\par\nobreak\vspace{1pt}%
}{%
  \end{minipage}\par\medskip
}

\newcommand{\add}[1]{\textcolor{black}{#1}}
\newcommand{\del}[1]{\textcolor{black}{\sout{#1}}}

\usepackage[T1]{fontenc}

\usepackage{microtype}

\usepackage{inconsolata}
\usepackage{csquotes}

\usepackage{todonotes}

\usepackage{cleveref}
\crefname{section}{Section}{Sections}
\Crefname{section}{Section}{Sections}
\crefname{subsection}{Section}{Sections}
\Crefname{subsection}{Section}{Sections}
\crefname{figure}{Figure}{Figures}
\Crefname{figure}{Figure}{Figures}
\crefname{table}{Table}{Tables}
\Crefname{table}{Table}{Tables}
\AtBeginDocument{}

\newcommand{\rs}[1]{\textcolor{brown!80}{[\sout{#1}]}}

\renewcommand{\rs}[1]{}

\newcommand{\model}[0]{MaRS\xspace}

\newcommand{\pz}{\hphantom{0}}

\title{Beyond Correctness:\\Measuring Reasoning Diversity in Large Language Models}

\ifarxiv
  \author[a]{Itai Mondshine}
  \author[a]{Ido Amos}
  \author[b]{Liat Ein-Dor}
  \author[b]{Guy Uziel}
  \author[b]{Ateret Anaby Tavor}
  \author[a]{Roy Schwartz}
  \affil[a]{The Hebrew University of Jerusalem, Israel}
  \affil[b]{IBM Research, Israel}
  \affil[ ]{\authorcr \tt \{itai.mondshine, ido.amos, roy.schwartz1\}@mail.huji.ac.il,
    \authorcr \tt \{liate, guy.uziel1, atereta\}@il.ibm.com}
\else
  \author[b]{Author Name}
  \affil[b]{Affiliation}
  \affil[ ]{\authorcr \tt email@example.com}
\fi

\begin{document}
\maketitle

\begin{abstract}

\add{Reasoning benchmarks are evaluated primarily with correctness-based metrics such as \passatk{}, which measure whether a model can solve a problem but not whether its solutions use different strategies, e.g., solving a quadratic equation by factoring or by the quadratic formula. We study this overlooked dimension as \emph{reasoning diversity}: the ability to solve the same problem in multiple valid ways. Automatic metrics mostly capture surface variation, while human and LLM judgments require a new inference per solution and yield no shared strategy representation. We instead learn a strategy-organized embedding space. We introduce the \textbf{Ma}thematical \textbf{R}easoning \textbf{S}trategies corpus~(\model), 7,626 solutions labeled under a shared taxonomy of 71 strategies, and use it to train an encoder that represents solutions by strategy rather than problem content or surface form. Our encoder outperforms all embedding baselines within problems and substantially improves cross-problem retrieval and clustering, generalizing to unseen problems with one encoding pass per solution. Using it to study diversity across ten LLMs, we find that post-training narrows strategy diversity, scale does not restore it, and the largest observed decline occurs during direct preference optimization (DPO). Together, these results establish \emph{strategy-level} diversity as a transferable complement to correctness.}

\end{abstract}

\section{Introduction}
\label{sec:intro}

\begin{figure}[t]
\centering
\includegraphics[width=\columnwidth,trim=18 44 40 27,clip]{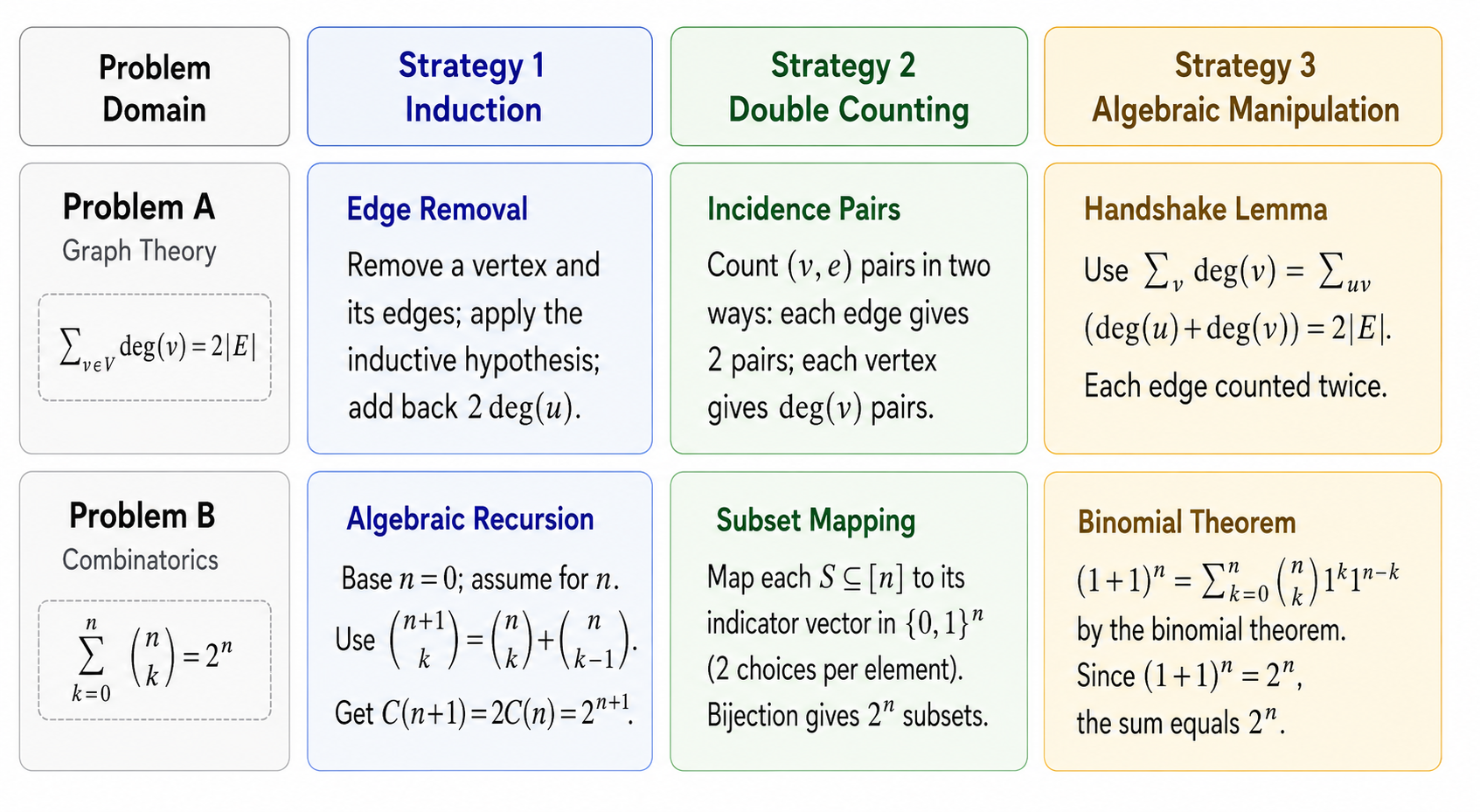}
\caption{\textbf{Two problems, three strategies.} Each row shows one problem
solved with three different strategies; each column shows the same strategy
recurring across domains with problem-specific implementations.}
\label{fig:two_problems}
\end{figure}

Inference-time reasoning methods often rely on multiple generations.
Verifier-based selection~\citep{lightman2023verify} and multi-agent
collaboration~\citep{yang2026multillm} sample many candidate
solutions, so their value depends not only on whether some candidate is correct, but on whether candidates explore meaningfully different approaches. The need for meaningful diversity also arises wherever tasks admit multiple valid outputs, from creative writing~\citep{gomezrodriguez2023confederacy} to synthetic data construction~\citep{shumailov2024collapse}.
These settings make \emph{strategy-level} diversity important: candidates that explore different approaches can improve robustness and broaden the range of solvable problems. Yet, this property remains difficult to study because prior work lacks a scalable, transferable method for measuring it. We study \emph{strategy-level} diversity: variation in the approach used to
solve a problem.
For example, \(\sum_{k=0}^{n}\binom{n}{k}=2^n\) can be shown either
combinatorially, by counting subsets of an \(n\)-element set, or algebraically,
by expanding \((1+1)^n\) with the binomial theorem, illustrating two distinct
reasoning strategies for the same problem. \add{\Cref{fig:two_problems} gives
further examples and shows the same strategies recurring across different
problems.} Such diversity is distinct from \emph{surface-level} diversity, where solutions differ in wording, notation, or exposition while preserving the same \emph{reasoning strategy}. Automatic metrics such as distinct $n$-gram diversity~\citep{li2016diversity}, Self-BLEU~\citep{zhu2018texygen}, equation-based measures~\citep{hu2026diver}, and embedding similarity~\citep{reimers2019sbert} are scalable, but assess how solutions are expressed rather than the reasoning strategies they follow. Consequently, shared scaffolding or strategy-preserving paraphrases can distort scores and even invert model rankings~\citep{lee2026approach}. Human annotation and LLM judges are capable of capturing strategy, but require strategy identity to be inferred anew for each problem, can be costly and inconsistent, and provide no reusable representation.

\add{To address this gap, we learn a \emph{reusable representation} of
reasoning strategy. Rather than assigning strategy labels separately for each
problem, we learn strategy similarity once and transfer it across problems.
Measuring diversity then reduces to clustering solutions in the learned space.}

\add{We instantiate this approach as follows. First, we introduce \model
(\textbf{Ma}thematical \textbf{R}easoning \textbf{S}trategies), comprising
7,626 solutions labeled with 71 canonical strategies through an LLM-assisted
pipeline, with the taxonomy consolidated and reviewed by an author
(\cref{sec:data}). To assess assignment quality, we conduct a blind audit with
two human annotators and two LLM judges outside the annotation pipeline. The
high agreement in this audit provides independent support for the reliability
of the LLM-assisted strategy annotations. Second, we train a strategy-aware
bi-encoder with a supervised contrastive objective (\cref{sec:model}). Rather
than predicting fixed labels, the encoder learns a reusable similarity space
for retrieval and clustering. We evaluate whether this space separates
strategies within a problem and aligns them across problems
(\cref{sec:experiments}). Our embedder outperforms all embedding baselines on
human- and LLM-tagged problems, reaching cross-problem ROC-AUC \(0.96\) versus
at most \(0.72\) for any baseline, and on strategies excluded from training it
reaches more than five times the best baseline's retrieval MAP
(\cref{sec:results}).}

\add{Finally, we introduce \emph{\strategyatk{}}, shifting repeated sampling
from correctness to diversity. Whereas \passatk{} asks whether \(k\) sampled
attempts contain a correct solution, \strategyatk{} counts the distinct
strategies among \(k\) correct solutions to the same problem. Across five
matched base-to-post-training comparisons, post-training consistently narrows
the set of strategies, and scale does not recover the loss. For
example, Qwen3-8B-base reaches \(\mathrm{strategy}@64{=}3.48\), versus \(1.15\)
after post-training. Tracing two checkpoint sequences shows
that the largest observed decline occurs during Direct Preference Optimization
(DPO; \citealp{rafailov2023direct}), while reinforcement learning with
verifiable rewards (RLVR; \citealp{lambert2024tulu3}) changes it only slightly
(\cref{sec:downstream}). The decline persists under an equal-budget evaluation
on 150 MATH-500 problems, where every model receives 64 attempts and all
non-empty generations are clustered regardless of correctness. At matched \passatk{}, base models exhibit
\(1.5\)--\(3.2\times\) more strategies.}

\add{Our contributions are threefold. (i) We construct \model, a corpus of
7,626 mathematical solutions labeled with 71 reasoning strategies through an
LLM-assisted pipeline, with the final taxonomy consolidated and reviewed by an
author. (ii) We train a strategy-aware encoder that compares
solutions by strategy with one encoding pass per solution and substantially
outperforms all tested baselines on cross-problem transfer. (iii) We introduce
\emph{\strategyatk{}}, an automatic measure of reasoning diversity, and apply it
to ten LLMs and two post-training sequences, showing that post-training narrows
the strategy space. Together, these contributions establish strategy-level
diversity as a transferable axis of evaluation: not only whether LLMs solve
problems, but how flexibly they do so.}\footnote{We will release the
taxonomy, annotated corpus, and encoder upon publication.}

\section{Background: From Surface Form to Strategy-Level Diversity}
\label{sec:background}

\subsection{Diversity in Sampling-Based Reasoning}
\label{sec:bg_diversity}

\add{Generation diversity is measured using distinct-$n$
\citep{li2016diversity}, Self-BLEU \citep{zhu2018texygen}, equation-based
measures \citep{hu2026diver}, embedding similarity
\citep{reimers2019sbert}, and the Vendi score
\citep{friedman2023vendi}. These metrics capture variation in form or
semantics rather than reasoning strategy~\citep{lee2026approach}: solutions may differ in wording
while using the same method, or appear similar while following different
methods. Semantic entropy~\citep{kuhn2023semantic} and
NoveltyBench~\citep{zhang2025noveltybench} instead group outputs into
equivalence classes; we focus on equivalence by reasoning
strategy.}

\add{Post-training can reduce output diversity. RLHF has been associated
with reduced diversity \citep{kirk2023rlhf}, and preference learning with mode
collapse \citep{zhang2025verbalized}. In mathematical reasoning, RLVR can
improve pass@1 while reducing diversity at larger $k$
\citep{yue2025rlvr}, with related work linking this behavior to diversity collapse under
mode-seeking divergence regularization \citep{zhu2025dphrl}. These findings motivate
measuring whether correct answers arise from distinct strategies.}
    
\subsection{Trajectory-Level Diversity Measures}
\label{sec:bg_trajectory_diversity}

\add{Prior work also compares full reasoning trajectories. Structural approaches represent trajectories
as graphs and compare them using graph-based similarity methods
\citep{bunke1997relation,shervashidze2011weisfeiler,bai2019simgnn}. Such methods depend on reliable parsing and graph-design choices.}

\subsection{From Strategy Judging to Strategy Representations}
\label{sec:bg_representation}

\add{Two studies are closest to our setting. \citet{yang2026strategy} measure
strategy diversity of model outputs on 80 problems from the Art of Problem Solving (AoPS)
archive\footnote{\url{https://artofproblemsolving.com}} using
problem-specific strategy families constructed by human coders, with model
outputs assigned by AI coders and human adjudication. \citet{lee2026approach}
show that standard similarity metrics emphasize surface form and instead use a
human-calibrated LLM judge. Both require strategy identity to be inferred anew
at evaluation time and produce no reusable cross-problem representation;
pairwise judging can additionally scale quadratically with the number of
solutions. We instead encode each solution once into a shared strategy space,
enabling cross-problem retrieval, clustering, and diversity measurement
without problem-specific annotation, LLM judging, or graph construction at
evaluation time.}

\begin{figure}[t]
\centering
\includegraphics[width=\columnwidth,trim=13 21 15 13,clip]{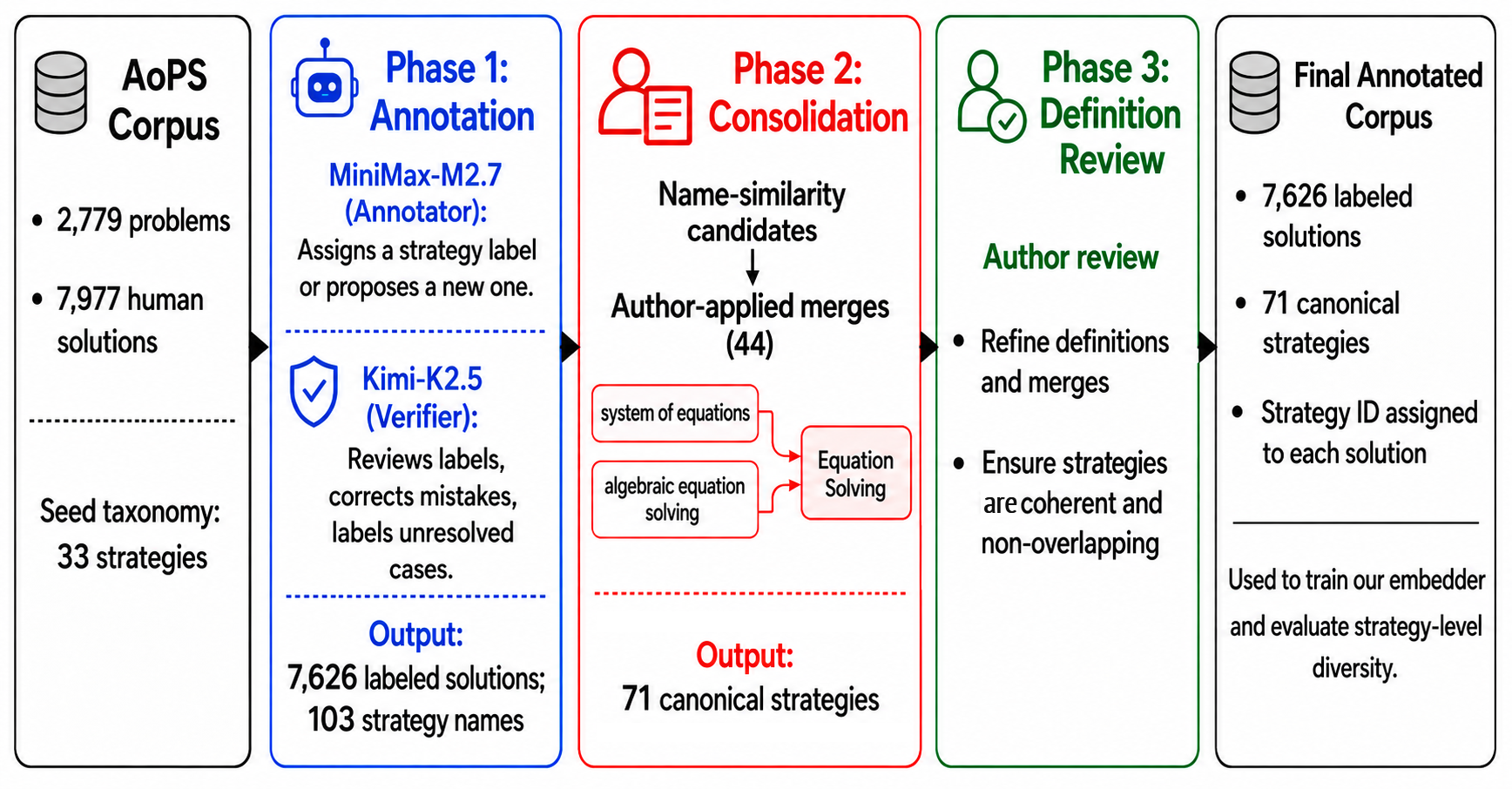}
\caption{\textbf{Three-phase annotation pipeline.}
An LLM annotator assigns strategy labels and a second, larger verifier reviews every
assignment~(Phase~1). Candidate duplicates are surfaced by name similarity,
and one author applies 44 merges to obtain 71 canonical strategies~(Phase~2),
followed by author review of the taxonomy~(Phase~3). Human review therefore
focuses on the taxonomy rather than 7,626 individual annotations.}
\label{fig:annotation_pipeline}
\end{figure}

\section{\model: The \textbf{Ma}thematical \textbf{R}easoning \textbf{S}trategies Corpus}
\label{sec:data}

Learning a reusable representation of reasoning strategies requires labels that
are consistent across problems. Existing strategy annotations are
defined separately for each problem~\citep{yang2026strategy}, making them difficult to compare or reuse.
We therefore construct, to our knowledge, the first corpus-scale dataset of
mathematical reasoning strategies: 7,626 human-authored solutions labeled
under a shared taxonomy of 71 canonical strategies.

\subsection{Data Collection}
\label{sec:data_collection}

We collect 3,409 AMC and AIME problems from the AoPS archive. After excluding problems whose statements depend on diagrams, we retain 2,779 problems and 7,977 human-written solutions~(2.87 solutions per problem). Some solutions include author-provided labels, but these do not always identify the reasoning strategy. A rule-based filter removes the 444 labels that denote a source, presentation style, or broad domain, and treats their solutions as unlabeled; the remaining labels serve as candidate seed labels.

\subsection{Annotation Pipeline}
\label{sec:taxonomy_construction}
We next expand these seed labels to the full corpus, assigning every solution a strategy under a shared taxonomy.
See~\cref{fig:annotation_pipeline} for illustration. ~\Cref{app:prompts} lists all the prompts we used.

\paragraph{Annotation and verification}
Our annotation follows a seeded open-set process. We initialize the taxonomy with
33 reasoning strategies identified in the author-provided AoPS labels. Each
solution receives a single \emph{dominant} strategy: the method responsible for
the decisive step, rather than every technique the solution invokes. For each
solution with a retained author-provided label, an LLM
annotator~(MiniMax-M2.7; \citealp{minimax2026m2}) verifies that the solution
uses the named strategy. Confirmed labels become strategy annotations, while
rejected cases return to the unlabeled pool. The annotator then assigns each
remaining solution a strategy or proposes a new one when necessary,
expanding the taxonomy to 103 strategies across six domains. A
second, larger LLM verifier~(Kimi-K2.5;
\citealp{moonshot2026kimik25}) independently reviews every assignment,
correcting errors and attempting to resolve remaining unlabeled cases. This
yields labels for 7,626 of the 7,977 solutions; we exclude the remaining 351 as
unresolved.

\paragraph{Consolidation and author review}
Because open-set annotation produces overlapping categories, we consolidate the 103 discovered strategies into 71
canonical strategies. Candidate duplicates are surfaced automatically by
name similarity; one of the authors inspects them against example solutions
and applies 44 merges, and then
reviews every resulting strategy definition, focusing human effort on the taxonomy rather
than on 7,626 individual annotations. \add{A blind audit of individual assignments is reported in \cref{app:blind_test}.}

\section{Learning Strategy Representations}
\label{sec:model}

The annotated corpus provides supervision for learning a reusable
representation of reasoning strategy. We embed solutions according to
\emph{how} they reason rather than \emph{what} they solve: same-strategy
solutions should be close across problems, while different strategies should be
separated.

\subsection{Learning Objective}

We train the encoder with a multi-positive supervised contrastive
objective~\citep{khosla2020supcon}: same-strategy solutions are positives,
and different-strategy solutions are negatives. Problem-grouped batches
provide hard negatives within problems, while positives may span problems,
encouraging strategy similarity over topical or lexical overlap.
The encoder learns a cross-problem similarity space rather than fixed labels.
See \Cref{app:training} for training details.

\subsection{Strategy Encoder}

We initialize the encoder with Qwen3-Embedding-4B~\citep{qwen3embedding},
freeze the backbone, and train LoRA adapters~\citep{hu2022lora}. The encoder
receives only the solution text, and not the
problem statement, to reduce reliance on topic overlap. Token states are
mean-pooled and $\ell_2$-normalized.

\section{Experimental Setup}
\label{sec:experiments}

\label{sec:exp_setup}

This section describes the datasets, baselines, and evaluation protocol used to assess the learned strategy representations, using math as a testbed.

\subsection{Datasets}
\label{sec:exp_data}

We train the strategy encoder on the LLM-annotated corpus from
\cref{sec:data} and evaluate on two held-out sets. The \emph{human-tagged} set contains 66 AoPS problems from \citet{yang2026strategy}, all excluded from encoder training. We retain their human-provided, problem-specific strategy labels and use them exclusively for \emph{within-problem} evaluation (\cref{sec:within_problem_results}), since the labels are not shared across problems. The \emph{LLM-tagged} set contains 4,581 solutions from held-out AoPS problems, annotated with our shared taxonomy, supporting \emph{cross-problem} evaluation
(\cref{sec:cross_problem_results}). Six strategies are also held out entirely from training.

\begin{table*}[t]
\centering
{\small\setlength{\tabcolsep}{2pt}\renewcommand{\arraystretch}{0.9}%
\begin{tabular}{l@{\hspace{8pt}}lcccccc:cccccc}
\toprule
\textbf{Type} & \textbf{Model} & \multicolumn{6}{c:}{\textbf{Within-Problem (Human)}} & \multicolumn{6}{c}{\textbf{Cross-Problem (LLM-Tagged)}} \\
\cmidrule(lr){3-8} \cmidrule(lr){9-14}
 & & \multicolumn{4}{c}{Retrieval} & \multicolumn{2}{c:}{Clustering} & \multicolumn{4}{c}{Retrieval} & \multicolumn{2}{c}{Clustering} \\
\cmidrule(lr){3-6} \cmidrule(lr){7-8} \cmidrule(lr){9-12} \cmidrule(lr){13-14}
 & & P@1 & MRR & MAP & AUC & Sil & NMI & P@1 & MRR & MAP & AUC & Sil & NMI \\
\midrule
\multirow{1}{*}{Ours} & \makebox[0pt][r]{\scriptsize 1}\hspace{1.4em}\textbf{Qwen3-Emb-4B + LoRA} & \textbf{0.808} & \textbf{0.895} & \textbf{0.886} & \textbf{0.821} & \pz\textbf{0.243} & \textbf{0.795} & \textbf{0.904} & \textbf{0.924} & \textbf{0.615} & \textbf{0.957} & \pz\textbf{0.218} & \textbf{0.724} \\
\noalign{\vskip 1.5pt}\hdashline\noalign{\vskip 3.5pt}
\multirow{5}{*}{\shortstack[l]{Instr.\\Emb.}} & \makebox[0pt][r]{\scriptsize 2}\hspace{1.4em}Qwen3-Emb-4B & 0.737 & 0.851 & 0.823 & 0.678 & \pz0.087 & 0.582 & 0.799 & 0.836 & 0.219 & 0.685 & $-$0.077 & 0.313 \\
 & \makebox[0pt][r]{\scriptsize 3}\hspace{1.4em}Qwen3-Emb-8B & 0.719 & 0.827 & 0.799 & 0.571 & \pz0.043 & 0.645 & 0.791 & 0.829 & 0.208 & 0.705 & $-$0.055 & 0.412 \\
 & \makebox[0pt][r]{\scriptsize 4}\hspace{1.4em}Qwen3-Emb-0.6B & 0.583 & 0.760 & 0.736 & 0.584 & \pz0.027 & 0.545 & 0.785 & 0.824 & 0.211 & 0.708 & $-$0.075 & 0.406 \\
 & \makebox[0pt][r]{\scriptsize 5}\hspace{1.4em}SFR-Mistral & 0.604 & 0.778 & 0.759 & 0.575 & \pz0.036 & 0.656 & 0.788 & 0.826 & 0.192 & 0.671 & $-$0.094 & 0.319 \\
 & \makebox[0pt][r]{\scriptsize 6}\hspace{1.4em}E5-Mistral-7B & 0.600 & 0.769 & 0.722 & 0.475 & $-$0.024 & 0.569 & 0.713 & 0.747 & 0.099 & 0.515 & $-$0.300 & 0.112 \\
\noalign{\vskip 1.5pt}\hdashline\noalign{\vskip 3.5pt}
\multirow{5}{*}{\shortstack[l]{General\\Emb.}} & \makebox[0pt][r]{\scriptsize 7}\hspace{1.4em}BGE-large & 0.730 & 0.846 & 0.815 & 0.644 & \pz0.067 & 0.652 & 0.789 & 0.828 & 0.196 & 0.697 & $-$0.056 & 0.373 \\
 & \makebox[0pt][r]{\scriptsize 8}\hspace{1.4em}E5-large-v2 & 0.682 & 0.818 & 0.789 & 0.640 & \pz0.040 & 0.628 & 0.789 & 0.828 & 0.190 & 0.662 & $-$0.038 & 0.210 \\
 & \makebox[0pt][r]{\scriptsize 9}\hspace{1.4em}MPNet & 0.620 & 0.785 & 0.765 & 0.597 & \pz0.021 & 0.601 & 0.780 & 0.819 & 0.189 & 0.722 & $-$0.100 & 0.379 \\
 & \makebox[0pt][r]{\scriptsize 10}\hspace{1.4em}MiniLM & 0.602 & 0.777 & 0.758 & 0.605 & \pz0.016 & 0.562 & 0.784 & 0.820 & 0.188 & 0.704 & $-$0.097 & 0.372 \\
 & \makebox[0pt][r]{\scriptsize 11}\hspace{1.4em}Sentence-BERT & 0.669 & 0.801 & 0.776 & 0.648 & \pz0.035 & 0.636 & 0.738 & 0.772 & 0.121 & 0.586 & $-$0.226 & 0.156 \\
\noalign{\vskip 1.5pt}\hdashline\noalign{\vskip 3.5pt}
\multirow{2}{*}{Lexical} & \makebox[0pt][r]{\scriptsize 12}\hspace{1.4em}TF-IDF & 0.742 & 0.849 & 0.820 & 0.665 & \pz0.053 & 0.695 & 0.764 & 0.808 & 0.161 & 0.630 & \pz0.019 & 0.249 \\
 & \makebox[0pt][r]{\scriptsize 13}\hspace{1.4em}BM25 & 0.652 & 0.805 & 0.778 & 0.629 & \pz0.000 & 0.616 & 0.768 & 0.807 & 0.161 & 0.609 & $-$0.132 & 0.066 \\
\noalign{\vskip 1.5pt}\hdashline\noalign{\vskip 3.5pt}
\multirow{2}{*}{\shortstack[l]{LLM\\judge}} & \makebox[0pt][r]{\scriptsize 14}\hspace{1.4em}Qwen3-4B & 0.787 & 0.879 & 0.792 & 0.665 & \pz0.164 & 0.677 & -- & -- & -- & -- & -- & -- \\
\noalign{\vskip 1.5pt}
\cdashline{2-14}
\noalign{\vskip 3.5pt}
 & \makebox[0pt][r]{\scriptsize 15}\hspace{1.4em}Qwen3.5-27B & 0.937 & 0.967 & 0.960 & 0.862 & \pz0.412 & 0.914 & -- & -- & -- & -- & -- & -- \\
\bottomrule
\end{tabular}
}
\caption{\textbf{Human within-problem and LLM-tagged cross-problem evaluation}.
AUC is ROC-AUC for same- vs.\ different-strategy pairs; Sil and NMI measure
clustering quality against reference strategy labels. Higher is better; bold
marks the best \emph{embedding} model per column. Rows~14--15 are pairwise LLM
judges, human split only (scale-matched Qwen3-4B, larger Qwen3.5-27B);
cross-problem cells are blank since ranking and clustering need the full
${\sim}$10.5M-pair judgment matrix. Judges also need one inference per pair and
yield no reusable representation.}
\label{tab:paired_results}
\end{table*}

\subsection{Baselines}
\label{sec:exp_models}

We compare against four baseline families that test whether strategy
similarity can be recovered without strategy-specific training.
\textbf{General-purpose embedders} include BGE-large~\citep{xiao2023cpack},
E5-large-v2~\citep{wang2022e5}, MPNet~\citep{song2020mpnet},
MiniLM~\citep{wang2020minilm}, and Sentence-BERT~\citep{reimers2019sbert}.
\textbf{Lexical baselines} are
TF-IDF~\citep{sparckjones1972idf} and BM25~\citep{robertson2009bm25}.
\textbf{Instruction-tuned embedders} include Qwen3-Embedding
(0.6B/4B/8B), SFR-Embedding-Mistral (SFR-Mistral)~\citep{meng2024sfr},
and E5-Mistral~\citep{wang2024improving}; the frozen Qwen3-Embedding-4B
backbone isolates the effect of our fine-tuning. Finally,
\textbf{LLM-as-a-judge baselines} determine whether two solutions use the same
strategy. We evaluate a scale-matched Qwen3-4B judge and a larger
Qwen3.5-27B judge, both zero-shot.\footnote{Judges score each solution pair by \(P(\text{Yes})\) for sharing a strategy,
replacing cosine similarity in all metrics. Unlike embedders, they also see
the problem statement. \add{See \cref{app:judge_prompts} for the prompt.}} Embedders reuse one vector per solution; judges require inference per pair, making exhaustive cross-problem evaluation prohibitive.
\subsection{Evaluation Tasks}

We evaluate the encoder through two complementary tasks.
\textbf{Within-problem} evaluation tests whether solutions to the same problem
separate by strategy despite lexical and topical overlap, isolating
\emph{how} a solution proceeds from \emph{what} problem it solves.
\textbf{Cross-problem} evaluation tests whether the same strategy aligns
across different problems, as required for a reusable representation.

Together, these settings assess both local separation and cross-problem
transfer. They also illustrate the scalability of learned representations: a
pairwise LLM judge requires inference over solution pairs, whereas an embedder
encodes each solution once and supports similarity search and clustering.

\subsection{Metrics}
\label{sec:exp_metrics}

We evaluate embeddings using two complementary families of metrics:
\emph{retrieval} metrics, which measure whether same-strategy solutions are
ranked ahead of different-strategy ones, and \emph{clustering} metrics, which
measure how well strategies form distinct groups in the embedding space.

\paragraph{Retrieval Metrics}
Using cosine similarity, \emph{P@1} is the fraction of queries whose nearest
neighbor has the same strategy \citep{manning2008ir}. \emph{MRR} measures the
rank of the first same-strategy result:
$\mathrm{MRR}=\frac{1}{|Q|}\sum_{q\in Q}1/r_q$, where $r_q$ is its rank~\citep{voorhees1999trec}. \emph{MAP} evaluates the ranking of all
same-strategy results \citep{manning2008ir}, while \emph{AUC} is the probability
that a same-strategy pair receives higher similarity than a different-strategy
pair \citep{fawcett2006roc}. For within-problem evaluation, each query is
ranked against the other solutions to the same problem, and scores are averaged
per problem and then over problems; for cross-problem evaluation, each query is
ranked against all solutions from other problems. AUC is computed over same- vs.\
different-strategy pairs within the same pool.

\paragraph{Clustering Metrics}
\emph{Silhouette} measures within-strategy cohesion and between-strategy
separation using the reference labels, with higher values indicating better
separation \citep{rousseeuw1987silhouette}. \emph{NMI}~\citep{strehl2002nmi} measures agreement
between clusters induced from the embeddings and the reference strategy labels,
ranging from $0$ (no agreement) to $1$ (identical partitions).

\section{Evaluating Strategy Representations}
\label{sec:results}

Having trained our encoder, we now turn to evaluating whether it separates strategies within and across problems. \Cref{tab:paired_results}
reports human within-problem and LLM cross-problem results%
.

\subsection{Within-Problem Strategy Separation}
\label{sec:within_problem_results}

\begin{figure}[t]
\centering
\includegraphics[width=\columnwidth,height=0.75\columnwidth,keepaspectratio]
{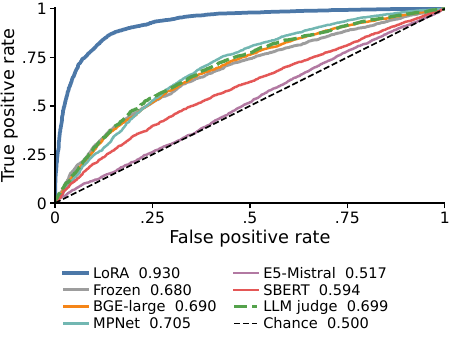}
\caption{\add{ROC curves for group-based strategy discrimination on the
LLM-tagged set. A pair is positive when both solutions use the same strategy.
Our embedder outperforms all embedding baselines and the Qwen3.5-27B pairwise
judge; the legend reports ROC-AUC for each model.}}
\label{fig:within_llm}
\end{figure}

\paragraph{\add{Comparison with Embedders.}}
Our embedder (row~1) outperforms all embedding and lexical baselines
(rows~2--13) across all six metrics. The largest improvements over the frozen
backbone (row~2) appear in global structure: ROC-AUC increases from $0.678$ to
$0.821$, silhouette from $0.087$ to $0.243$, and NMI from $0.582$ to $0.795$.
On NMI, it also exceeds the strongest baseline, TF-IDF (row~12; $0.695$).
The smaller gains in P@1, MRR, and MAP suggest that lexical overlap can help
retrieve a same-strategy neighbor within a problem without producing an equally
coherent strategy space. Because these labels come from independent human
annotators~\citep{yang2026strategy}, rather than our LLM annotation pipeline,
the gains suggest that the encoder learns transferable strategy structure
rather than merely reproducing biases in the \model{} annotations.
\add{The larger LLM-tagged split shows the same pattern
(\cref{fig:within_llm}; \cref{app:within_llm}).}

\paragraph{Comparison with LLM Judges.}
At matched scale, our embedder outperforms the Qwen3-4B
pairwise judge (row 14) on every metric, including
ROC-AUC (\(0.821\) vs.\ \(0.665\)) and silhouette
(\(0.243\) vs.\ \(0.164\)). The larger Qwen3.5-27B
judge (row 15) performs better on this human-tagged
within-problem set, but requires joint inference over
every solution pair and produces no reusable strategy
representation. Without a comparable 27B strategy encoder,
this comparison cannot isolate the effects of model scale
and pairwise access.

\begin{figure}[t]
\centering
\includegraphics[width=\columnwidth,height=0.72\columnwidth,keepaspectratio]
{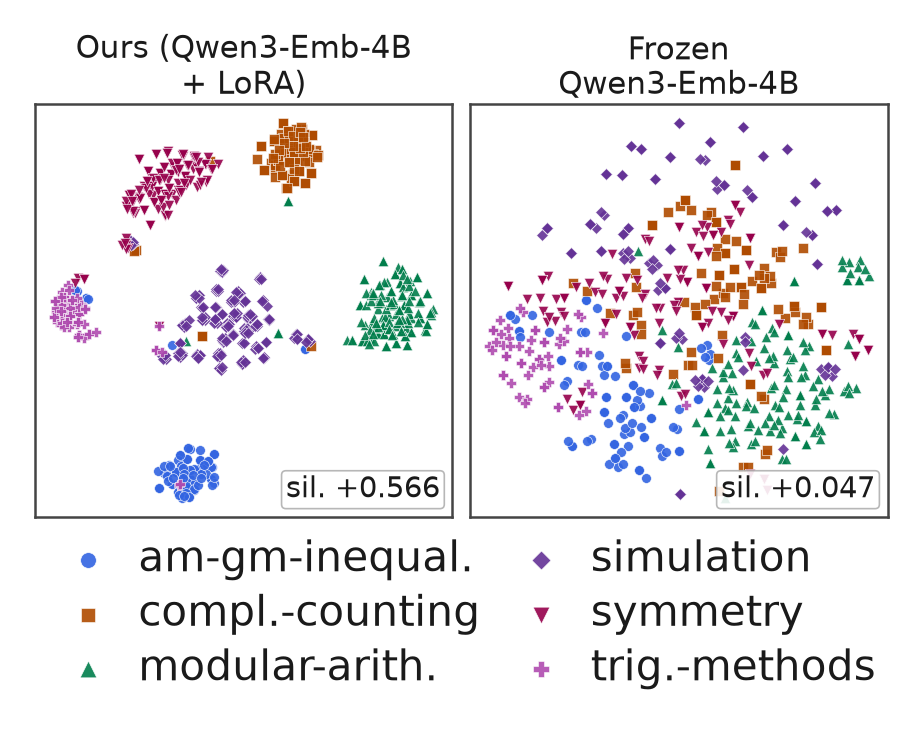}
\caption{t-SNE of 664 solutions spanning six strategies
held out entirely from training. Our embedder groups several of these strategies
(left; silhouette $0.566$), more clearly than the frozen backbone (right; $0.047$).
Colors and markers denote strategies.}
\label{fig:tsne_unseen_relation}
\end{figure}

\subsection{Cross-Problem Strategy Generalization}
\label{sec:cross_problem_results}

\paragraph{\add{Seen Strategies.}}
Cross-problem evaluation tests whether strategy structure transfers beyond problem-specific wording. Our embedder (row~1) outperforms all embedding and lexical baselines (rows~2--13) across retrieval and clustering, reaching P@1 $0.904$, MAP $0.615$, ROC-AUC $0.957$, silhouette $0.218$, and NMI $0.724$. The gap in P@1 is still large ($0.904$ vs.\ $0.799$ for the strongest baseline, row~2), yet baselines are surprisingly strong on this metric: retrieving a single same-strategy neighbor is often possible from shared lexical or structural cues, such as characteristic notation or equation forms. The gap widens sharply deeper in the ranking (MAP $0.615$ vs.\ $0.219$), and nearly all baselines have negative silhouette, so general-purpose representations do not form a coherent cross-problem strategy space. Scaling the frozen Qwen3 encoder from $0.6$B to $8$B (rows~2--4) does not close the gap, indicating that the gains come from strategy-aware fine-tuning rather than scale. We omit cross-problem results for pairwise LLM judges, which would require ${\sim}10.5$M judgments.

\paragraph{\add{Unseen Strategies.}}
Our embedder also generalizes to unseen strategies. On 664 solutions from six held-out strategies, it achieves MAP 0.592, versus 0.106 for the frozen backbone. \Cref{fig:tsne_unseen_relation} shows that these strategies form distinct groups under our embedder but remain intermixed under the backbone, supporting transfer beyond the supervised labels.

\begin{figure*}[t]
\centering
\includegraphics[width=0.94\textwidth]{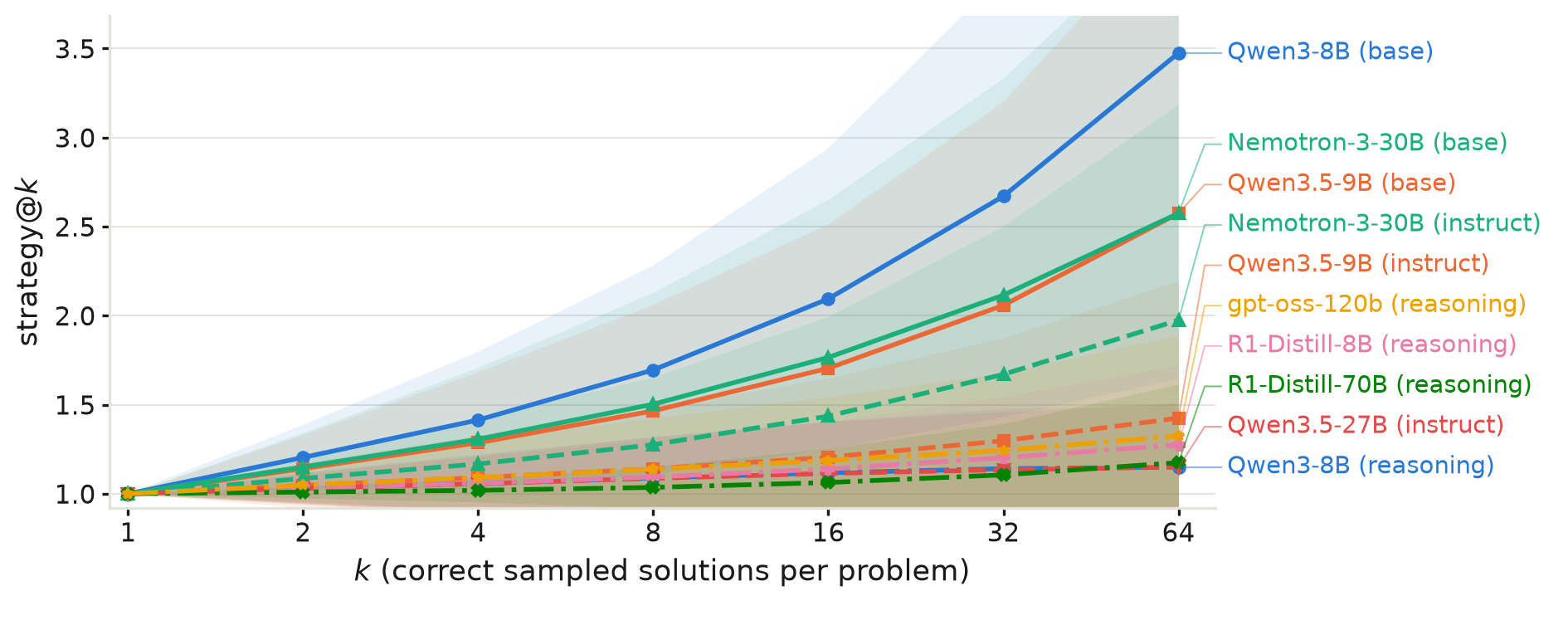}
\caption{\strategyatk{} across ten models (shaded band $=\pm1$ std across
problems). Colour identifies the pretrained model and line style the training type
(solid $=$ base, dashed $=$ instruct, dash-dot $=$ reasoning), so each matched
base/post-trained pair shares a hue. See \cref{subsec:setup} for the protocol.}
\label{fig:discovery_curve}
\end{figure*}

\section{Measuring Strategy Diversity Across Models}
\label{sec:downstream}

\looseness=-1 Having shown that our embedder captures reasoning strategy, we use it to compare
strategy diversity across models under repeated sampling. We consider two
complementary protocols (\cref{subsec:setup}): a correctness-conditioned
evaluation that measures diversity among \(k\) correct solutions, and an
equal-budget evaluation that measures accuracy and diversity from the same
\(k\) generation attempts. Using these protocols,
we show that post-training narrows the strategy space
(\cref{subsec:diversity_72}), with the largest observed decline occurring
during DPO (\cref{subsec:which-stage}).

\subsection{Measuring Diversity with
\texorpdfstring{\boldmath\strategyatk{}}{strategy@k}}
\label{subsec:setup}

\looseness=-1 We evaluate strategy diversity under two complementary
protocols. In both, solutions are embedded as unit vectors
and clustered using average-linkage agglomerative clustering
with cosine distance. For problem \(x\), the resulting cluster
count \(\hat K_x\) estimates the number of distinct strategies,
and \(\strategyatk=\frac{1}{|X|}\sum_{x\in X}\hat K_x\).
We use a single global clustering threshold,
\(\tau=0.88\), calibrated once on the 63 human-tagged
problems containing at least two strategy-labeled solutions
and held fixed across all models, problems, and protocols.
Importantly, our conclusions are robust to this choice:
model rankings and the base-to-post-training diversity gap
remain stable across \(\tau\in[0.78,0.96]\) and under the
threshold-free Vendi Score (\cref{app:threshold}).
For \(k<64\), both protocols use exact rarefaction
\citep{hurlbert1971rarefaction} over their corresponding 64-sample pool:
correct solutions in the correctness-conditioned protocol
and generation attempts in the equal-budget protocol
(\cref{app:rarefaction}).

\paragraph{Correctness-conditioned protocol.}
\looseness=-1 \add{Our main evaluation measures diversity among \(k\) correct solutions. We
sample 50 problems uniformly from the integer-answer subset of
MATH-500~\citep{lightman2023verify} and retain the 40 for which every model
produces 64 correct solutions, enabling like-for-like comparison at every
\(k\). For each model--problem pair, we sample until 64 correct solutions are
collected or 640 attempts are used. Incorrect generations are excluded so that
\strategyatk{} captures diversity among successful reasoning strategies rather
than variation in failure modes.}

\paragraph{Equal-budget protocol.}
\looseness=-1 \add{To test whether the findings depend on conditioning on correctness or on
the jointly solvable problem set, we also use an equal-budget evaluation. Each
model receives exactly 64 attempts on all 150 level-4--5 integer-answer
MATH-500 problems, and every non-empty generation, correct or incorrect, is
embedded and clustered. This allows \passatk{} and strategy diversity to be
measured from the same \(k\) generation attempts. Because incorrect generations
may form spurious clusters that reflect failure modes rather than meaningful
reasoning strategies, we additionally use an LLM judge, blind to model identity
and correctness, to discard clusters without a recognizable strategy and merge
clusters that share the same core method
(\cref{app:equal_budget_hard}).}

\looseness=-1 \add{Full generation details for both protocols are provided in
\cref{app:generation}. Because the encoder is trained on AoPS but evaluated on
MATH-500, we additionally verify that the \model{} taxonomy covers MATH-500
solutions (\cref{app:math500_transfer}).}
\subsection{Post-Training Narrows the Strategy Space}
\label{subsec:diversity_72}

\looseness=-1 \Cref{fig:discovery_curve} shows a consistent gap between base and
post-trained models. Across the three matched pairs in the figure, base
checkpoints discover more strategies as \(k\) increases. At \(k{=}64\),
base models reach \(\mathrm{strategy}@64\geq2.58\), whereas their
post-trained counterparts range from \(1.15\) to \(1.98\).
Matched pairs show substantial declines: Qwen3-8B falls from \(3.48\) to
\(1.15\), Qwen3.5-9B from \(2.58\) to \(1.43\), and
Nemotron-3-Nano-30B-A3B from \(2.58\) to \(1.98\)
~\citep{nvidia2025nemotron3}. \add{All three declines are significant under
a paired Wilcoxon signed-rank test over the 40 problems
(\(p{=}2{\times}10^{-7}\), \(2{\times}10^{-4}\), and \(0.013\),
respectively).} Larger post-trained models do not recover this diversity:
gpt-oss-120b reaches \(1.32\)~\citep{openai2025gptoss}, while
DeepSeek-R1-Distill-Llama-70B reaches \(1.18\)
~\citep{deepseekai2025deepseekr1}, below its 8B counterpart at \(1.27\).

\looseness=-1 \add{The same pattern holds under the equal-budget protocol,
which measures diversity across all generated approaches, including
unsuccessful ones. Across all four matched families, strategy diversity
falls by \(35\)--\(66\%\) from base to post-trained models. After refining
clusters with the blind LLM judge, the decline remains \(34\)--\(57\%\),
suggesting that the result is not driven solely by spurious clusters
from failed generations (\cref{app:equal_budget_hard}).}

\begin{figure}[t]
\centering
\includegraphics[height=3.8cm,width=\linewidth,keepaspectratio]{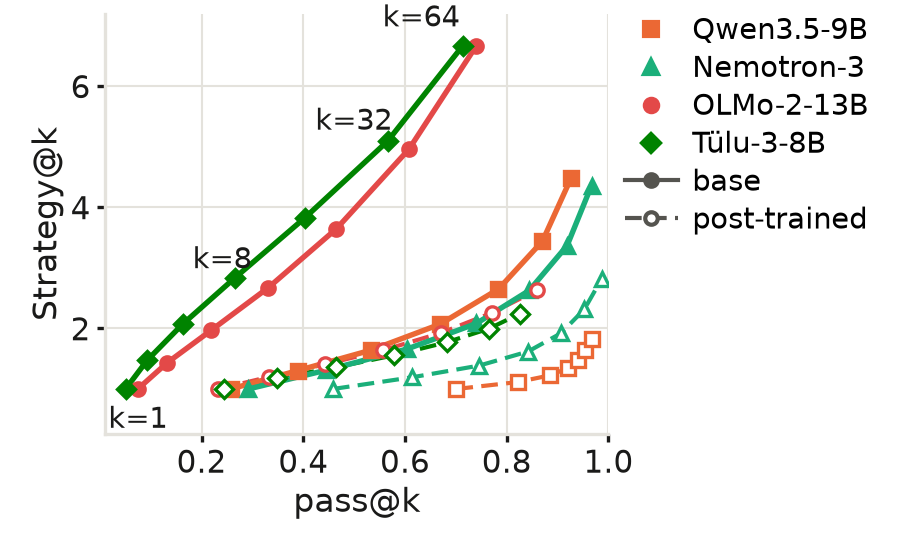}
\caption{\textbf{Accuracy--diversity Pareto plot under
an equal attempt budget.} \passatk{} versus strategy
diversity for \(k\in\{1,2,4,8,16,32,64\}\), computed
from the same 64 attempts on 150 level-4--5 MATH-500
problems. Diversity includes both correct and incorrect
generations, capturing variation in generated approaches
rather than exclusively successful strategies. Solid
lines denote base models and dashed lines post-trained
models. Each curve runs from \(k{=}1\) (lower left)
to \(k{=}64\).}
\label{fig:pareto_budget}
\end{figure}

\looseness=-1 \add{The Pareto plot in \cref{fig:pareto_budget} shows how this diversity
loss relates to accuracy. Post-training generally improves \passatk{} at smaller budgets, but
as \(k\) grows \passatk{} largely saturates and the accuracy gap narrows while
the diversity gap remains. When base and post-trained models are compared at
the same \passatk{}, base models exhibit \(1.5\)--\(3.2\times\) more
strategies.}

\begin{figure}[t]
\centering
\includegraphics[height=3.8cm,width=\linewidth,keepaspectratio]{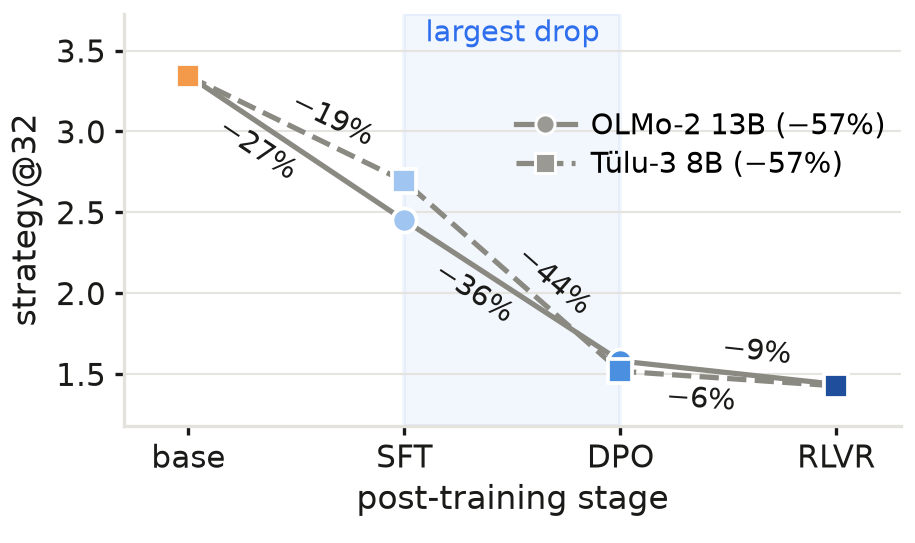}
\caption{\add{\textbf{The largest observed decline in strategy diversity occurs
during DPO.} \(\mathrm{strategy}@32\) across the OLMo-2 13B and Tülu-3 8B
post-training sequences. Labels show the relative change between consecutive
checkpoints: SFT produces a moderate decline, DPO the largest, and RLVR only a
small additional change.}}
\label{fig:ladder-slope}
\end{figure}

\subsection{The Largest Observed Decline Occurs During DPO}
\label{subsec:which-stage}

\looseness=-1 \add{To identify where strategy diversity declines, we analyze two complete
post-training sequences: OLMo-2 13B~\citep{olmo2024olmo2} and Tülu-3
8B~\citep{lambert2024tulu3}, each spanning base, SFT, DPO, and RLVR
checkpoints.\footnote{\add{We evaluate the released checkpoints. Each DPO
checkpoint is initialized from the SFT checkpoint and trained on a
model-specific preference mixture; see \cref{app:equal_budget_hard}.}} Because each stage starts from the preceding checkpoint, we
compare consecutive checkpoints and report \(\mathrm{strategy}@32\) on the
shared problems for which every checkpoint produces 32 correct solutions.}

\looseness=-1 \add{\Cref{fig:ladder-slope} shows the same pattern in both families. Strategy
diversity falls by \(57\%\) overall: SFT reduces diversity by \(19\)--\(27\%\),
DPO by \(36\)--\(44\%\), and RLVR by only \(6\)--\(9\%\). The equal-budget
analysis preserves the same ordering (SFT \(-26\)/\(-20\%\), DPO
\(-42\)/\(-53\%\), and RLVR \(-8\)/\(-10\%\) for OLMo-2/Tülu-3).}

\looseness=-1 \add{One possible explanation is that preference optimization concentrates
probability mass on a narrower set of preferred methods
~\citep{lanchantin2025divpo}. The smaller change during RLVR is consistent
with this narrowing largely occurring earlier in the pipeline. These
comparisons are descriptive, however, and do not isolate the DPO objective
from differences in training data or recipe details.}
\section{Conclusion}
\label{sec:conclusion}

\add{Reasoning diversity lacks a reusable strategy-level benchmark and scalable
metric: existing measures capture lexical, semantic, or answer-level
variation rather than distinct reasoning strategies. We address this gap with
\model, the \textbf{Ma}thematical \textbf{R}easoning \textbf{S}trategies
corpus, which organizes human-authored solutions under a cross-problem
taxonomy, and with a strategy-aware encoder that supports retrieval and
clustering and transfers to unseen strategies. We introduce
\strategyatk{} for measuring the successful strategies discovered
through repeated sampling. Across model families and post-training sequences,
post-training consistently narrows the strategy space, scale does not recover
the loss, and the largest observed decline occurs during DPO. This pattern
persists under an equal attempt budget and when incorrect generations are
included; even at matched \passatk{}, base models exhibit greater strategy
diversity. These results establish strategy diversity as a complementary axis
of reasoning evaluation and motivate studying whether preserving it improves
robustness and generalization beyond mathematics.}

\section*{Limitations}
\label{sec:limitations}

\paragraph{Taxonomy granularity}
All analyses depend on the granularity of our 71 canonical strategies. Although
every merge was made and every definition reviewed by an author, alternative
taxonomies could reasonably merge or split strategies differently, potentially
changing the measured structure.

\paragraph{Single dominant strategy per solution}
We label each solution with one dominant strategy, although solutions can be
compositional, e.g., a symmetry argument followed by an algebraic reduction.
Collapsing such solutions to one label discards secondary strategies, so
\strategyatk{} may undercount diversity arising from combinations of known
strategies. This limitation may be more important for longer reasoning chains
or agent trajectories; multi-label or step-level strategy annotation is a
natural extension.

\paragraph{Reliance on LLM-assigned labels}
Manual annotation requires substantial mathematical expertise and is difficult
to scale, so we use an LLM-assisted pipeline, with the taxonomy consolidated
and reviewed by an author. Individual assignments were not exhaustively
reviewed by humans, so residual annotation noise may remain. We partly address
this using an independent human-tagged set of 66 problems and a blind audit of
individual assignments (\cref{app:blind_test}).

\paragraph{Limited stage-wise evidence}
The largest observed decline in strategy diversity during preference
optimization is based on two complete checkpoint sequences
(\cref{subsec:which-stage}). Their agreement across model families strengthens
the result, but these comparisons cannot separate the DPO objective from its
training data or establish that the pattern generalizes to larger or newer
models.

\paragraph{Focus on mathematical reasoning}
Mathematics provides a controlled setting in which reasoning strategies are
relatively recognizable. This may overstate how clearly strategies can be
defined in less structured domains. Whether the taxonomy, encoder, and
\strategyatk{} framework transfer to programming, scientific discovery, or
open-ended planning remains an open question.
\section*{Ethical Considerations}
\label{sec:ethics}

\add{The \model dataset follows the intellectual-property and licensing terms of its source material. AMC and AIME problems are owned by the Mathematical Association of America (MAA) and, following direct communication with the MAA, are used under the \href{https://creativecommons.org/licenses/by-nc-sa/4.0/}{\textsc{CC BY-NC-SA 4.0}} license. Accordingly, \model is released for non-commercial academic research with appropriate attribution, and derivative releases must preserve the same ShareAlike and non-commercial restrictions.}

\bibliography{references}

\appendix

\raggedbottom

\section{The \model{} Corpus}
\label[appendix]{app:sec_data}
\subsection{Annotation Prompts}
\label[appendix]{app:prompts}

\add{This subsection reports the prompts used for the annotation pipeline
(\cref{sec:taxonomy_construction}). Placeholders are filled at run time;
\texttt{\{methods\_str\}} contains the current strategy taxonomy.}

\label[appendix]{app:annotation_prompts}

\add{The Annotator labels solutions in two passes: Pass~A verifies
author-provided labels, while Pass~B labels unlabeled solutions. A second, larger
Verifier independently re-checks every assignment. Each annotation pass uses
three paraphrased prompts at \(T{=}0\), aggregated by majority vote; we report
one representative template per pass. Outputs follow the shown JSON schemas.
The subsequent 103-to-71 strategy consolidation was performed manually by the authors, without an LLM prompt,
and is described in \cref{sec:taxonomy_construction}.}

\subsubsection{Pass A: Labeled Solutions}
\label[appendix]{app:pass_a}

\begin{promptbox}{System prompt:}
\begin{lstlisting}[style=prompt]
You are an expert competition-math grader. Given a problem, a solution, and a claimed method name, decide whether the solution genuinely uses that method.

Methods are APPROACHES (Casework, Generating Functions, Coordinate Bash) -- NOT toolkits (Algebra, Trigonometry, Calculus). If the claimed name is a toolkit rather than a method, set verified=false and explain.

Always respond with strict JSON exactly matching the requested schema.
\end{lstlisting}
\end{promptbox}

\begin{promptbox}{User prompt:}
\begin{lstlisting}[style=prompt]
[PROBLEM]
{problem}

[SOLUTION -- claimed title: "{title}"]
{solution}

[METHODS AVAILABLE]
{methods_str}

QUESTION: Does the solution above genuinely use the method named "{title}"?

If the title corresponds to one of the methods in the list above (exactly or as a synonym), set matched_method_id to that method's id.
If the title represents a real method NOT yet in the list, set is_novel_method=true, matched_method_id to a normalized form of the title (lowercase, hyphenated), and provide a novel_method_description.
If the title doesn't describe any clear method (e.g., it's a quality descriptor like "Fast" or a toolkit like "Algebra"), set verified=false.
If you genuinely cannot tell, set matched_method_id="unknown".

Respond in strict JSON:
{
  "verified": true | false,
  "matched_method_id": "<an id from list, OR normalized novel id, OR 'unknown'>",
  "is_novel_method": true | false,
  "novel_method_description": "<one sentence; ONLY if is_novel_method=true; else null>",
  "reasoning": "<one short sentence>",
  "confidence": "high" | "medium" | "low"
}
\end{lstlisting}
\end{promptbox}

\subsubsection{Pass B: Unlabeled Solutions}
\label[appendix]{app:pass_b}

\begin{promptbox}{System prompt:}
\begin{lstlisting}[style=prompt]
You are an expert competition-math grader. Given a problem and a solution, classify which method (approach) the solution uses.

Methods are APPROACHES (Casework, Generating Functions, Coordinate Bash) -- NOT toolkits. If the solution uses, e.g., algebra in service of casework, classify it as casework, not as algebra.

You have three valid choices: (1) an existing method's id from the list, (2) propose_new with a canonical_name + description for a method genuinely missing from the list, or (3) "unknown" if the solution does not clearly fit any single method. Always respond with strict JSON only.
\end{lstlisting}
\end{promptbox}

\begin{promptbox}{User prompt:}
\begin{lstlisting}[style=prompt]
[PROBLEM]
{problem}

[SOLUTION]
{solution}

[METHODS AVAILABLE -- choose ONE existing id, propose_new, or unknown]
{methods_str}

QUESTION: Which method does this solution use?

Rules:
- If one of the existing methods clearly fits, set method_choice to that id.
- If no existing method fits but you can name the real method, set method_choice="propose_new" and fill in proposed_new_method.
- If you cannot identify a single clear method (e.g., the solution is a brief guess-and-check, or genuinely a hybrid with no dominant approach), set method_choice="unknown".

Respond in strict JSON:
{
  "method_choice": "<existing id | 'propose_new' | 'unknown'>",
  "proposed_new_method": {
    "canonical_name": "<short canonical name>",
    "description": "<one sentence>",
    "why_existing_methods_dont_fit": "<one sentence>"
  },
  "reasoning": "<one sentence>",
  "confidence": "high" | "medium" | "low"
}

(omit proposed_new_method or set it to null unless method_choice="propose_new")
\end{lstlisting}
\end{promptbox}

\subsubsection{Final Verification}
\label[appendix]{app:verifier}

\add{The Verifier independently re-checks each tentative label, using
same-domain strategies as reassignment candidates.}

\begin{promptbox}{System prompt:}
\begin{lstlisting}[style=prompt]
You are a senior competition-math grader. You will review a tentative method classification produced by a smaller model and either confirm or correct it. Always respond with strict JSON.
\end{lstlisting}
\end{promptbox}

\begin{promptbox}{User prompt:}
\begin{lstlisting}[style=prompt]
[PROBLEM]
{problem}

[SOLUTION]
{solution}

[TENTATIVE CLASSIFICATION]
Method id: {assigned_method_id}
Method name: {assigned_method_name}
Method description: {assigned_method_description}

QUESTION: Is this classification correct?

- If yes, set agrees=true.
- If you would assign a different method (must be in the list below), set agrees=false and suggested_method=<existing id>.
- If the solution doesn't fit any method cleanly, set suggested_method="unknown".

[METHODS AVAILABLE FOR REASSIGNMENT]
{methods_str}

Respond in strict JSON:
{
  "agrees": true | false,
  "suggested_method": "<existing id | 'unknown' | null>",
  "reasoning": "<one sentence>"
}
\end{lstlisting}
\end{promptbox}
\subsection{Blind Audit of Strategy Assignments}
\label[appendix]{app:blind_test}

\begin{figure}[t]
  \centering
  \includegraphics[width=\columnwidth]{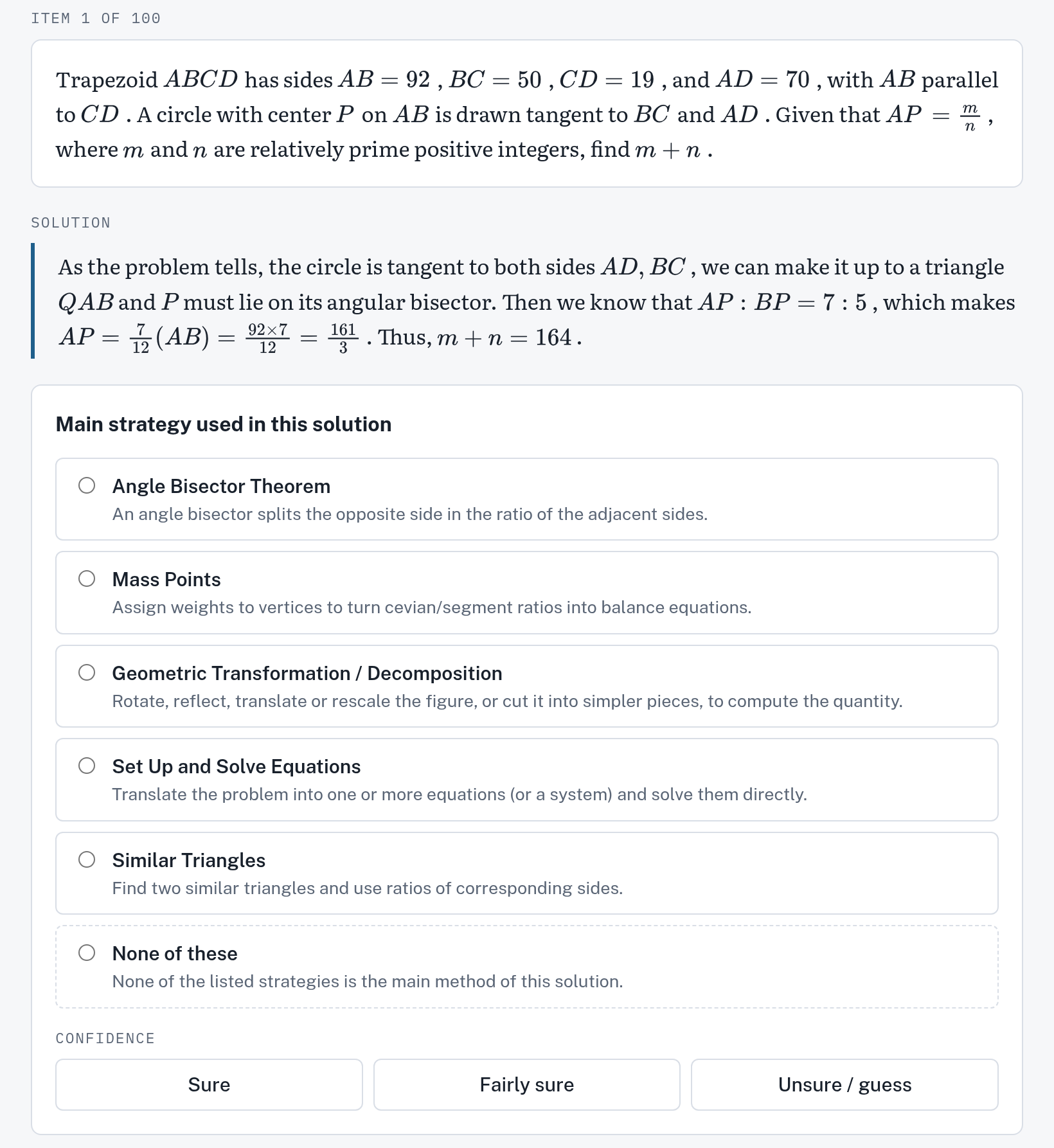}
  \caption{\add{One item of the blind audit as shown to annotators. The \model{} label (here, angle bisector theorem) is not marked among the options.}}
  \label{fig:blind_test}
\end{figure}

\add{Because the 7,626 individual strategy assignments were produced through
an LLM-assisted pipeline and were not exhaustively reviewed by humans, we
conduct a blind audit to assess whether they are supported by independent
judgment. The audit contains 100 labeled solutions, 20 from each of five
domains, covering 70 of the 71 strategies (\cref{fig:blind_test}). Each item
shows a problem and one human-written solution, with author-provided labels
removed, and asks for its main strategy among five candidates plus
\emph{None of these}. The candidates include the \model{} label and four
distractors, preferentially drawn from strategies assigned to other solutions
of the same problem, making the alternatives plausible while differing in
method. The \model{} label is never identified. In 15 catch items, it is
removed entirely, making \emph{None of these} the correct response.}

\add{Two human annotators independently completed all 100 items. On non-catch
items, human agreement with the \model{} labels was 86\%, with
human--human agreement of Cohen's $\kappa=0.75$. Two LLM judges outside the
annotation pipeline, Claude Opus~5.5 and Claude Sonnet~5.5, each completed the
audit five times and agreed with \model{} on 83.1\% (82.4--84.7\%) and 78.4\%
(75.3--80.0\%) of non-catch items, respectively, compared with a 17\% chance
rate. The LLM judgments also aligned closely with human judgments
(Cohen's $\kappa=0.85$; Krippendorff's $\alpha=0.87$). On catch items, where
the \model{} label was absent, raters selected \emph{None of these} in 75\% of
human and 71\% of LLM judgments. Disagreement was concentrated at ambiguous
boundaries: agreement with \model{} was 82--87\% for specific techniques but
58--62\% for five broad merged categories. Overall, the audit provides strong
support for the quality of the \model{} assignments, with residual ambiguity
concentrated between neighboring strategies.}

\section{Learning Strategy Representations}
\label[appendix]{app:sec_model}
\subsection{Training and Hyperparameter Details}
\label[appendix]{app:training}

\add{Our primary model uses Qwen3-Embedding-4B, with a
Qwen3-Embedding-0.6B variant for the efficient setting. We freeze the backbone
and train LoRA adapters~\citep{hu2022lora} with rank \(r=16\), scaling
\(\alpha=32\), and dropout \(0.05\), applied to the attention
(\(q,k,v,o\)) and MLP (\(\mathrm{gate},\mathrm{up},\mathrm{down}\))
projections, corresponding to approximately \(0.8\%\) trainable parameters for
the 4B model. Inputs contain only the solution text, prefixed with
\texttt{Solution:}; the problem statement is withheld. We truncate to 1024
tokens, mean-pool token states, and \(\ell_2\)-normalize the embedding.}

\add{We train with a multi-positive supervised contrastive
objective~\citep{khosla2020supcon} at temperature \(\tau=0.05\). Batches group
solutions by problem, with up to 16 solutions per problem and 40 per batch,
creating same-problem, different-strategy hard negatives; same-strategy
positives may span problems.}

\add{We use AdamW with learning rate \(10^{-5}\), weight decay \(0.01\), a
cosine schedule with \(5\%\) linear warmup, and gradient clipping at \(1.0\),
without gradient accumulation. Training runs for 6 epochs (2{,}838 steps): an
initial 3 epochs followed by three 1-epoch warm restarts from the previous best
checkpoint, reinitializing the optimizer and schedule. We evaluate every 130
steps and at each epoch end, selecting the checkpoint with highest
within-problem pairwise ROC-AUC on the validation set. We use seed 0; unless
otherwise stated, the 0.6B variant uses the same configuration.}  %

\section{Experimental Setup}
\label[appendix]{app:sec_experiments}
\subsection{LLM-Judge Baselines}
\label[appendix]{app:judge_prompts}

\add{The pairwise LLM judges in \cref{sec:results} use the zero-shot template
below with thinking disabled. Problem statements are clipped to 1{,}500
characters and solutions to 3{,}000. For each pair, we score
\(P(\texttt{Yes})\), renormalized over the \texttt{Yes}/\texttt{No} tokens
and symmetrized over pair order. The resulting pairwise score matrix is
evaluated with the same retrieval and clustering metrics as the embedders.}

\begin{promptbox}{User prompt --- same-or-different strategy:}
\begin{lstlisting}[style=prompt]
Problem:
{problem}

Solution 1:
{solution_a}

Solution 2:
{solution_b}

Do these two solutions use the SAME solution method? Reply with exactly one word: Yes or No.
\end{lstlisting}
\end{promptbox}

\section{Evaluating Strategy Representations}
\label[appendix]{app:figures}

\setcounter{topnumber}{4}
\setcounter{bottomnumber}{2}
\setcounter{totalnumber}{6}
\renewcommand{\topfraction}{0.92}
\renewcommand{\bottomfraction}{0.5}
\renewcommand{\textfraction}{0.06}
\renewcommand{\floatpagefraction}{0.7}

\subsection{Strategy Separation on the LLM-Tagged Split}
\label[appendix]{app:within_llm}

\add{\cref{tab:within_llm_full} reports group-based strategy separation on
the LLM-tagged split, our largest separation setting: 3{,}543 triplets over
2{,}622 solutions from 133 held-out problem groups. These groups are inherited
from the source split and can each mix several AoPS problems, so many
same-strategy pairs span different problems. The evaluation is therefore
group-based rather than within-problem, which is why the main text uses the
human-tagged split for within-problem evaluation. Our embedder (row~1)
leads every column, by $+0.203$ triplet accuracy, $+0.223$ ROC-AUC, $+0.202$
MAP and $+0.269$ NMI over the strongest baseline (the frozen backbone under
last-token pooling, row~2). Scaling the frozen Qwen3 embedder barely matters
(ROC-AUC $0.695$ at $0.6$B, $0.707$ at $4$B, $0.692$ at $8$B), a spread of
$0.015$ against our $0.223$ gain from fine-tuning. Our embedder is also the
only model with clearly positive silhouette ($0.366$); all thirteen embedding
and lexical baselines are at or below zero, so no off-the-shelf space groups
same-strategy solutions more tightly than different-strategy ones, even where
pair separability is above chance.}

\add{The lexical baselines lose the strong standing they have on the human-tagged
split: TF-IDF and BM25 reach only $0.641$ and $0.627$ accuracy, below every
neural encoder except E5-Mistral-7B and Sentence-BERT, likely because with
$19.7$ solutions over $9.5$ strategies per group, shared wording no longer
tracks shared method. Neither LLM judge leads here: the Qwen3.5-27B judge
(row~15) is level with the frozen backbone ($0.721$ accuracy, $0.699$ ROC-AUC),
and the scale-matched Qwen3-4B judge (row~16) falls below all embedding
baselines except E5-Mistral-7B and Sentence-BERT ($0.616$ accuracy, $0.605$
ROC-AUC). The 27B judge's advantage on the human-tagged split therefore does
not carry over to this larger split.}

\begin{table*}[t]
\centering
\scalebox{0.8}{
\begin{tabular}{llccccccc}
\toprule
\textbf{Type} & \textbf{Model} & \multicolumn{5}{c}{\textbf{Retrieval}} & \multicolumn{2}{c}{\textbf{Clustering}} \\
\cmidrule(lr){3-7} \cmidrule(lr){8-9}
 & & Acc & P@1 & MRR & MAP & AUC & Sil & NMI \\
\midrule
\multirow{1}{*}{Fine-tuned} & \makebox[0pt][r]{\scriptsize 1}\hspace{1em}\textbf{Qwen3-Emb-4B + LoRA} & \pz\textbf{0.933} & \pz\textbf{0.903} & \pz\textbf{0.938} & \pz\textbf{0.913} & \pz\textbf{0.930} & \pz\textbf{0.366} & \pz\textbf{0.750} \\
\hdashline
\multirow{6}{*}{\shortstack[l]{Instruction-\\Embedding}} & \makebox[0pt][r]{\scriptsize 2}\hspace{1em}Qwen3-Emb-4B (last) & \pz0.730 & \pz0.746 & \pz0.828 & \pz0.711 & \pz0.707 & $-$0.004 & \pz0.481 \\
 & \makebox[0pt][r]{\scriptsize 3}\hspace{1em}Qwen3-Emb-4B (mean) & \pz0.703 & \pz0.742 & \pz0.825 & \pz0.700 & \pz0.680 & $-$0.012 & \pz0.456 \\
 & \makebox[0pt][r]{\scriptsize 4}\hspace{1em}Qwen3-Emb-8B & \pz0.714 & \pz0.710 & \pz0.807 & \pz0.694 & \pz0.692 & $-$0.015 & \pz0.477 \\
 & \makebox[0pt][r]{\scriptsize 5}\hspace{1em}Qwen3-Emb-0.6B & \pz0.711 & \pz0.723 & \pz0.816 & \pz0.698 & \pz0.695 & $-$0.015 & \pz0.478 \\
 & \makebox[0pt][r]{\scriptsize 6}\hspace{1em}SFR-Mistral & \pz0.695 & \pz0.711 & \pz0.803 & \pz0.677 & \pz0.661 & $-$0.028 & \pz0.434 \\
 & \makebox[0pt][r]{\scriptsize 7}\hspace{1em}E5-Mistral-7B & \pz0.538 & \pz0.556 & \pz0.689 & \pz0.549 & \pz0.517 & $-$0.162 & \pz0.319 \\
\hdashline
\multirow{5}{*}{\shortstack[l]{General-\\Embedding}} & \makebox[0pt][r]{\scriptsize 8}\hspace{1em}BGE-large & \pz0.705 & \pz0.698 & \pz0.800 & \pz0.685 & \pz0.690 & $-$0.017 & \pz0.455 \\
 & \makebox[0pt][r]{\scriptsize 9}\hspace{1em}E5-large-v2 & \pz0.690 & \pz0.712 & \pz0.805 & \pz0.676 & \pz0.663 & $-$0.016 & \pz0.440 \\
 & \makebox[0pt][r]{\scriptsize 10}\hspace{1em}MPNet & \pz0.717 & \pz0.698 & \pz0.798 & \pz0.686 & \pz0.705 & $-$0.026 & \pz0.456 \\
 & \makebox[0pt][r]{\scriptsize 11}\hspace{1em}MiniLM & \pz0.703 & \pz0.701 & \pz0.798 & \pz0.681 & \pz0.691 & $-$0.025 & \pz0.457 \\
 & \makebox[0pt][r]{\scriptsize 12}\hspace{1em}Sentence-BERT & \pz0.613 & \pz0.618 & \pz0.737 & \pz0.601 & \pz0.594 & $-$0.091 & \pz0.371 \\
\hdashline
\multirow{2}{*}{Lexical} & \makebox[0pt][r]{\scriptsize 13}\hspace{1em}TF-IDF & \pz0.641 & \pz0.696 & \pz0.793 & \pz0.644 & \pz0.627 & $-$0.005 & \pz0.414 \\
 & \makebox[0pt][r]{\scriptsize 14}\hspace{1em}BM25 & \pz0.627 & \pz0.670 & \pz0.774 & \pz0.634 & \pz0.613 & $-$0.021 & \pz0.361 \\
\hdashline
\multirow{2}{*}{LLM-Judge} & \makebox[0pt][r]{\scriptsize 15}\hspace{1em}Qwen3.5-27B & \pz0.721 & \pz0.699 & \pz0.803 & \pz0.696 & \pz0.699 & \pz0.008 & \pz0.477 \\
 & \makebox[0pt][r]{\scriptsize 16}\hspace{1em}Qwen3-4B & \pz0.616 & \pz0.635 & \pz0.755 & \pz0.613 & \pz0.605 & $-$0.001 & \pz0.362 \\
\bottomrule
\end{tabular}
}
\caption{\del{Within-problem}\add{Group-based} strategy separation on the LLM-tagged split, in the
layout of \cref{tab:paired_results}. Acc = triplet accuracy, AUC = same- vs.\
different-strategy pair separability, Sil = silhouette, NMI against the reference
strategies. Higher is better; bold = best per column among the \emph{embedding}
models. Dashed rules separate model types. Rows~15--16 are pairwise judges scored
on the same matrices at $O(N^2)$ cost rather than a reusable representation, and
are not bolded. Unlike on the human-tagged split, neither judge leads here:
the Qwen3.5-27B judge (row~15) is level with the frozen backbone, and the
scale-matched Qwen3-4B judge (row~16) falls below most embedding baselines. Size: 3{,}543 triplets over 2{,}622 solutions
from 133 held-out problem groups, averaging $19.7$ solutions and $9.5$ annotated
strategies per group\add{; a group can mix several AoPS problems, so this is not a strictly within-problem evaluation}.}
\label{tab:within_llm_full}
\end{table*}

\section{Measuring Strategy Diversity Across Models}
\label[appendix]{app:sec_downstream}
\subsection{Robustness of \texorpdfstring{\strategyatk{}}{strategy@k} to Clustering Choices}
\label[appendix]{app:threshold}

\add{\strategyatk{} converts solution embeddings into discrete clusters, so
its value may depend on the clustering threshold. We test robustness in two
ways: by varying the threshold and by replacing clustering with a
threshold-free diversity measure.}

\paragraph{\add{Threshold sweep.}}
\add{We recompute \(\mathrm{strategy}@64\) for
\(\tau\in\{0.78,0.79,\dots,0.96\}\). All matched base/post-trained pairs
preserve the same ordering throughout the sweep, and the overall model ranking
remains stable (Spearman \(\rho\ge0.93\)).}

\begin{figure}[t]
\centering
\includegraphics[width=\columnwidth]{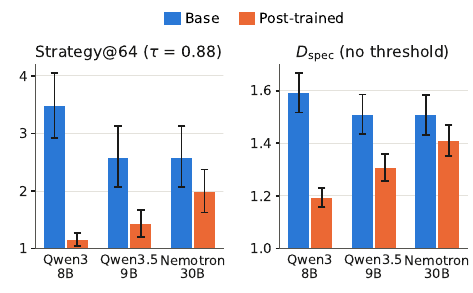}
\caption{\add{\textbf{Robustness to clustering choices.}
Mean diversity over the same 40 MATH-500 problems using
\(\mathrm{strategy}@64\) (left) and threshold-free spectral diversity
\(D_{\mathrm{spec}}\) (right). Error bars show 95\% bootstrap CIs.}}
\label{fig:spectral_threshold_free}
\end{figure}

\paragraph{\add{Threshold-free diversity.}}
\add{As a threshold-free check, we compute the Vendi
Score~\citep{friedman2023vendi} directly from the normalized solution
embeddings. Using the cosine-kernel matrix \(K_{ij}=z_i^\top z_j\) and the
normalized eigenvalues \(\lambda_i\) of \(K/k\), we define
\(D_{\mathrm{spec}}=\exp(-\sum_i\lambda_i\log\lambda_i)\).
Unlike \strategyatk{}, this measure requires neither clustering nor a
threshold and captures continuous diversity in the embedding space.}

\add{The threshold-free measure closely agrees with
\(\mathrm{strategy}@64\) across models (Spearman \(\rho{=}0.99\)), and every
matched base model remains more diverse than its post-trained counterpart
(\cref{fig:spectral_threshold_free}).} %
\subsection{Estimating \strategyatk{} by Rarefaction}
\label[appendix]{app:rarefaction}

\add{For each model--problem pair, we collect \(n{=}64\) correct solutions but
report \strategyatk{} at several smaller budgets \(k\). Simply choosing one
subset of \(k\) solutions would make the result depend on an arbitrary
subsample and discard information from the remaining solutions. Instead, we
cluster all 64 solutions once and ask: \emph{if we sampled \(k\) of these
solutions uniformly at random, how many of the observed strategy clusters
would we expect to see?} Rarefaction computes this expectation exactly, without
repeated subsampling.}

\paragraph{\add{Estimator.}}
\add{Suppose the 64 solutions form \(m\) strategy clusters
\(C_1,\ldots,C_m\), where cluster \(C_i\) contains \(n_i\) solutions. A random
subset of \(k\) solutions contains strategy \(C_i\) unless all \(k\) samples
come from the other \(n-n_i\) solutions. Thus, the probability that strategy
\(C_i\) appears is
\(\Pr[S\cap C_i\neq\emptyset]
=1-\binom{n-n_i}{k}/\binom{n}{k}\).
Summing this probability over all clusters gives the expected number of
distinct strategies,
\(\mathbb{E}[K_k]
=\sum_{i=1}^{m}\left(1-\binom{n-n_i}{k}/\binom{n}{k}\right)\).
We average this quantity across problems to obtain \strategyatk{}.}

\add{This is the classical rarefaction estimator~\citep{hurlbert1971rarefaction},
with strategy clusters replacing species. It uses all 64 solutions to estimate
every \(k\), introduces no Monte-Carlo subsampling variance, and yields a
monotone discovery curve. At \(k{=}1\), exactly one strategy is observed; at
\(k{=}64\), the estimator recovers the full number of observed clusters.}

\paragraph{\add{Relation to \passatk{}.}}
\add{Rarefaction closely parallels \passatk{}. If \(c\) of \(n\) sampled
solutions are correct, then
\(\mathrm{pass}@k=1-\binom{n-c}{k}/\binom{n}{k}\),
the probability that at least one correct solution appears in a random subset
of size \(k\). \strategyatk{} applies the same idea separately to each strategy
cluster and sums the probabilities that each strategy is represented.} %
\subsection{Generation Protocol for \texorpdfstring{\strategyatk{}}{strategy@k}}
\label[appendix]{app:generation}

\add{This paragraph describes the generation and sampling protocol used for the
\strategyatk{} evaluation in \cref{fig:discovery_curve}.}

\paragraph{\add{Stopping rule.}}
\add{For each model--problem pair, we draw independent samples in parallel
batches until 64 correct solutions are collected. No failed generation is
individually retried: each attempt is an independent sample from the same
prompt and decoding configuration. We use a default budget of 640 attempts
per model--problem pair and stop early after three consecutive batches with
no new correct solution.}

\paragraph{\add{Sampling settings.}}
\add{All models sample at temperature \(0.9\), held fixed across attempts.
Base models receive a five-shot plain-text completion prompt using worked
MATH-500 examples disjoint from the evaluation set. Instruct models receive
a chat prompt with thinking disabled and a 2{,}048-token generation budget.
All generation prompts and model-specific formatting details are provided \cref{app:prompts}.}

\paragraph{\add{Correctness.}}
\add{We evaluate the integer-answer subset of MATH-500, allowing correctness
to be determined exactly from the final \texttt{\textbackslash boxed\{\}}
answer. Incorrect, empty, unparsable, and truncated generations are excluded
from the Strategy@k solution pool but still count toward the generation
budget.}

\paragraph{\add{Problem set.}}
\add{We uniformly sample 50 problems from the integer-answer subset of
MATH-500~\citep{lightman2023verify}. We retain 40 problems for which all
evaluated models obtain 64 correct solutions and use this same fixed set at
every \(k\), ensuring that cross-model differences cannot arise from changes
in the evaluated problem set.} %
\subsection{Transfer of the Strategy Space to MATH-500}
\label[appendix]{app:math500_transfer}

\begin{figure*}[!t]
\centering
\includegraphics[width=\textwidth]{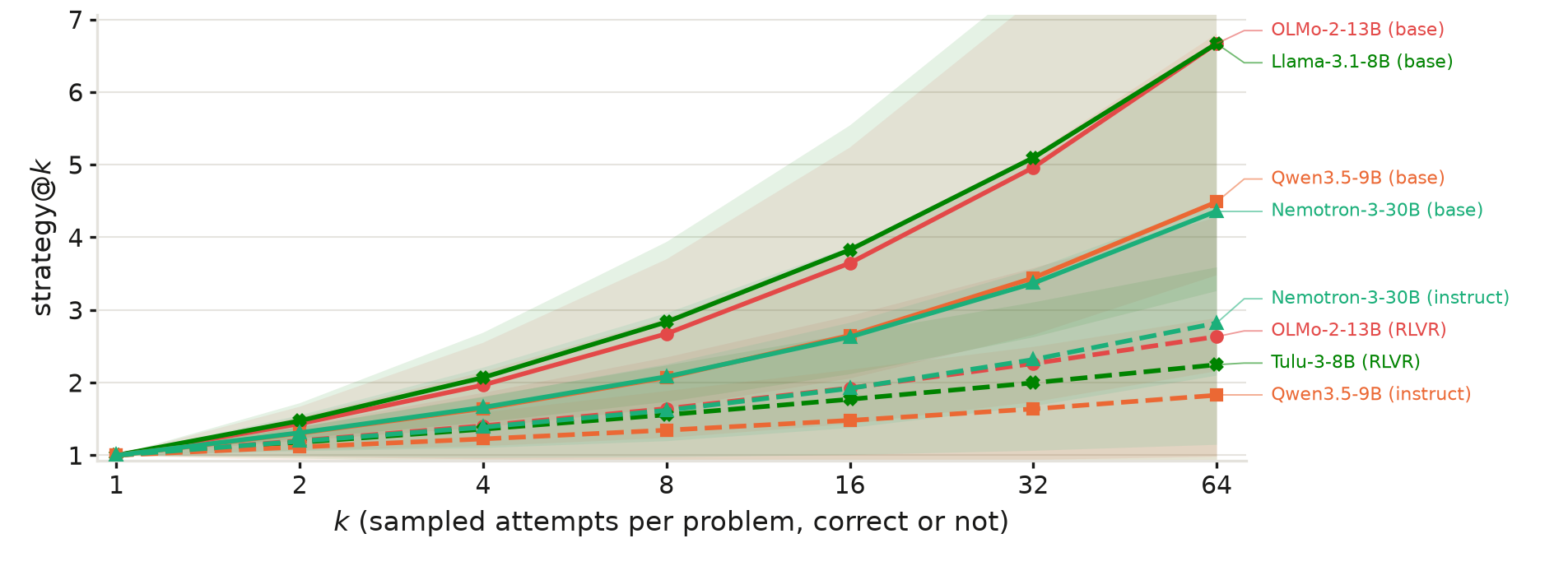}
\caption{\add{\strategyatk{} under an equal budget of 64 attempts per problem
on 150 hard MATH-500 problems, counting both correct and incorrect attempts.
Solid lines denote base models and dashed lines post-trained models.}}
\label{fig:equal_budget_hard}
\end{figure*}

\add{\model{} is built from AoPS AMC/AIME solutions, while \strategyatk{} is
evaluated on MATH-500. To test whether the \model{} taxonomy transfers, we use
gpt-oss-120b as an independent judge to annotate all solutions produced for
the 40 MATH-500 problems used in our main \strategyatk{} experiment. For each
solution, the judge assigns either one of the 71 \model{} strategies, a new
strategy, or \emph{unknown}.}

\paragraph{\add{Taxonomy coverage.}}
\add{gpt-oss-120b assigns 94.0\% of MATH-500 solutions to an existing \model{}
strategy, with 1.2\% labeled as novel and 4.8\% as unknown. The MATH-500
solutions use 30 of the 71 \model{} strategies, suggesting that most solutions
fall within the learned taxonomy while covering only a subset of it.} %
\subsection{Equal-Budget \texorpdfstring{\strategyatk{}}{strategy@k}}
\label[appendix]{app:equal_budget_hard}

\paragraph{\add{Setup.}}
\add{This appendix details the equal-budget protocol of \cref{subsec:setup}.
The twelve evaluated checkpoints are the matched base and post-trained
versions of Qwen3.5-9B and
Nemotron-3-Nano-30B-A3B~\citep{nvidia2025nemotron3}, together with the base,
SFT, DPO, and RLVR stages of OLMo-2-13B~\citep{olmo2024olmo2} and
Tülu-3-8B~\citep{lambert2024tulu3}. Attempts are sampled at temperature
\(0.9\) with the prompts of \cref{app:generation}. Empty completions (67 of
\(115{,}200\) attempts) count toward the budget but contribute no strategy.
Differences between models are tested per problem with a Wilcoxon signed-rank
test.}

\paragraph{\add{Results.}}
\add{\Cref{fig:equal_budget_hard} shows the curves behind the
\(35\)--\(66\%\) decline reported in \cref{subsec:diversity_72}:
\(\mathrm{strategy}@64\) falls from \(4.49\) to \(1.83\) for Qwen3.5-9B,
\(4.36\) to \(2.82\) for Nemotron-3-Nano-30B-A3B, \(6.67\) to \(2.63\) for
OLMo-2-13B, and \(6.67\) to \(2.25\) for Tülu-3-8B (\(p<10^{-11}\) for each),
while \(\mathrm{pass}@64\) rises by only \(0.02\)--\(0.12\). Every base curve
is still rising at \(k{=}64\), whereas post-trained curves flatten earlier,
matching \cref{fig:discovery_curve}. Restricting to the 70 problems solved at
least once by every model preserves the same ordering. The result does not
depend on the clustering threshold: at every
\(\tau\in\{0.78,0.79,\dots,0.96\}\), every family declines (by
\(20\)--\(70\%\); Wilcoxon \(p<10^{-4}\) for each), and DPO is the largest
stage in both checkpoint sequences.}

\paragraph{\add{Post-Training Stages.}}
\add{The stage-wise percentages in \cref{subsec:which-stage} correspond to the
following absolute changes in \(\mathrm{strategy}@64\) for OLMo-2 and Tülu-3:
SFT lowers it by \(1.71\) and \(1.33\) (\(p<10^{-8}\)), DPO by \(2.08\) and
\(2.84\) (\(p<10^{-19}\)), and RLVR by only \(0.24\) (\(p{=}0.02\)) and
\(0.25\) (\(p{=}0.006\)).}

\add{We evaluate the released checkpoints and did not train any stage
ourselves. In both sequences the DPO checkpoint is initialized from the SFT
checkpoint and trained on a model-specific preference mixture: about 273k
preference pairs for Tülu-3-8B and about 378k for OLMo-2-13B. For Tülu-3-8B,
the released configuration is one epoch at learning rate
\(5{\times}10^{-7}\), effective batch size 128, maximum sequence length
2{,}048, and KL penalty coefficient 5~\citep{lambert2024tulu3}; OLMo-2 follows
the Tülu-3 recipe with its own SFT and preference
mixtures~\citep{olmo2024olmo2}. The DPO stage therefore changes the objective
and the training data together, which is why we do not attribute the decline
to the objective alone.}

\begin{figure}[t]
\centering
\includegraphics[width=\columnwidth]{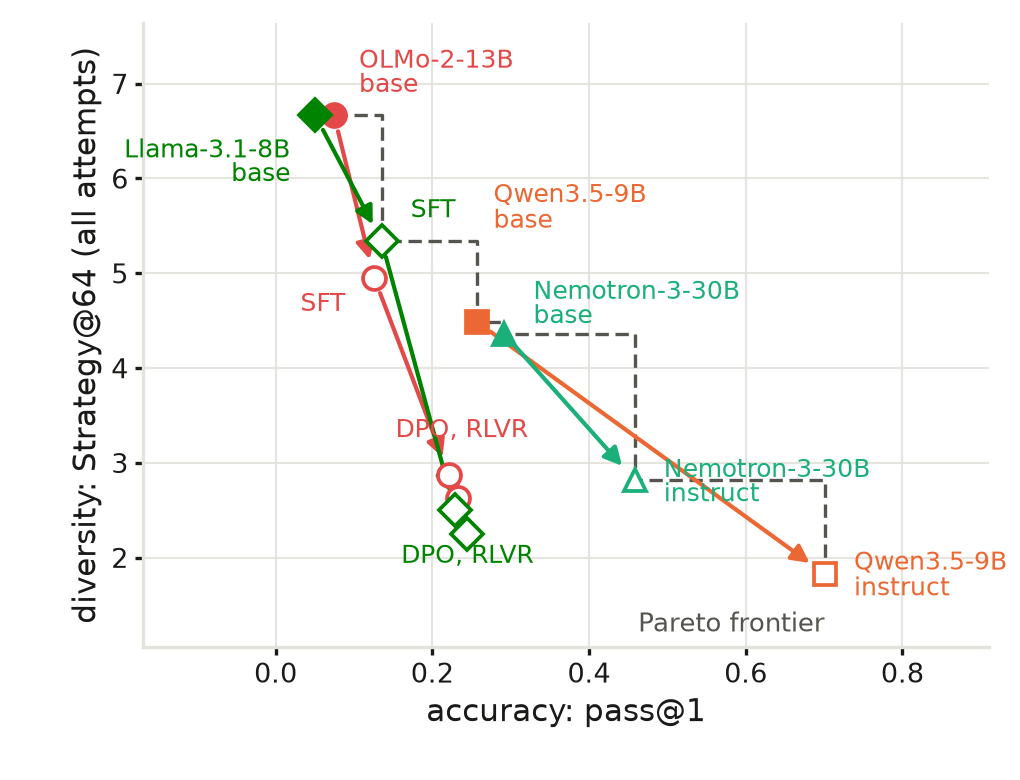}
\caption{\add{Accuracy--diversity trade-off on 150 hard MATH-500 problems
under the same 64-attempt budget. The x-axis shows accuracy and the y-axis
shows \(\mathrm{strategy}@64\) over all attempts. Arrows connect successive
post-training stages.}}
\label{fig:pareto_hard}
\end{figure}

\paragraph{\add{Accuracy--Diversity Trade-Off.}}
\add{\Cref{fig:pareto_hard} places each checkpoint in accuracy--diversity
space. The diversity loss is not simply the price of higher accuracy.
Qwen3.5-9B base is both more accurate (\(26\%\) of attempts correct
vs.\ \(23\%\) and \(24\%\)) and more diverse (\(4.49\) vs.\ \(2.63\) and
\(2.25\) strategies) than the final OLMo-2 and Tülu-3 checkpoints. Within
each family, interpolating the base model's trajectory to the accuracy of its
post-trained release still leaves the post-trained model \(0.72\)--\(3.05\)
strategies lower.}

\paragraph{\add{Robustness to Over-Splitting.}}
\add{The LLM judge of \cref{subsec:setup} is
gpt-oss-120b~\citep{openai2025gptoss}, applied in two steps whose decision
rules were fixed before judging. First, it decides whether each of the
\(8{,}305\) clusters follows a recognizable method even if the answer is
wrong; \(6{,}571\) pass, and on a blind sample of 300 clusters it agrees with
a second judge (Claude) on \(82\%\) (\(\kappa{=}0.53\)). Second, for each
model and problem it partitions the surviving clusters into sets sharing one
core method, twice with the clusters in independent random orders. Our main
rule merges two clusters only if both runs merge them; a lenient rule merges
them if either run does.}

\add{Under the main rule, \(\mathrm{strategy}@64\) still decreases by
\(34\)--\(57\%\) from base to post-trained models in all four families
(\(p<10^{-10}\)); the lenient rule gives \(27\)--\(50\%\) (\(p<10^{-8}\)).
The stage ordering is unchanged: DPO remains the largest decline (\(0.90\) and
\(1.29\) for OLMo-2 and Tülu-3), SFT is smaller (\(0.41\) and \(0.53\),
\(p<0.01\)), and RLVR is not significant. Same-method judgments are noisy (the
two orderings agree with adjusted Rand index \(0.61\)), so we rely on the
decline persisting under both rules rather than on the exact counts.}

\end{document}